\documentclass[11pt]{article}

\usepackage[final]{acl}

\usepackage{times}
\usepackage{latexsym}

\usepackage[utf8]{inputenc}

\usepackage[T1]{fontenc}
\usepackage{microtype,inconsolata}
\usepackage{graphicx,booktabs,amsmath,amssymb,array,tabularx}
\usepackage{placeins}

\usepackage{xcolor}
\usepackage{fvextra}
\usepackage[skins,breakable]{tcolorbox}
\definecolor{promptframe}{HTML}{8095AB}
\definecolor{promptbackground}{HTML}{F7F9FC}
\definecolor{prompttitle}{HTML}{E8EEF5}
\definecolor{promptink}{HTML}{253A50}
\newtcolorbox{promptbox}[1]{
  enhanced,breakable,
  colback=promptbackground,colframe=promptframe,
  colbacktitle=prompttitle,coltitle=promptink,
  title={#1},fonttitle=\sffamily\bfseries\small,
  boxrule=0.5pt,arc=1.5mm,boxsep=0pt,
  left=2.5mm,right=2.5mm,top=2mm,bottom=2mm,
  toptitle=1.5mm,bottomtitle=1.5mm,
  before skip=9pt,after skip=9pt
}

\newcommand{\correct}{\textsc{correct}}
\newcommand{\errlabel}{\mbox{\textsc{error}}}
\newcommand{\inherited}{\mbox{\textsc{inherited}}}
\newcolumntype{Y}{>{\raggedright\arraybackslash}X}
\title{Pessimistic Process Supervision for Medical Reasoning}

\author{
\textbf{Mohamed Imed Eddine Ghebriout\textsuperscript{1}}\thanks{%
  \raggedright Corresponding author:\\
  \texttt{imed-eddine.ghebriout@loria.fr}}, 
 \textbf{Gaël Guibon\textsuperscript{1,2}},
 \textbf{Ivan Lerner\textsuperscript{3,4,5}},
 \textbf{Christophe Cerisara\textsuperscript{1}}
\\
\\
 \textsuperscript{1}\small Université de Lorraine, CNRS, LORIA, F-54000 Nancy, France\\
 \textsuperscript{2}\small Université Sorbonne Paris Nord, CNRS, Laboratoire d’Informatique de Paris Nord, LIPN, F-93430 Villetaneuse, France\\
 \textsuperscript{3}\small Inserm, Centre de Recherche des Cordeliers, Université Paris Cité, Sorbonne Université, F-75006 Paris, France\\
 \textsuperscript{4}\small HeKA, Inria Paris, F-75012 Paris, France\\
 \textsuperscript{5}\small Department of Medical Informatics, Assistance Publique Hôpitaux de Paris, Georges Pompidou European Hospital
}

\begin{document}
\maketitle

\begin{abstract}
Early errors in medical reasoning may causally propagate to later reasoning steps and should therefore be detected and handled has soon as possible. We propose a pessimistic process reward model (PRM) that distinguishes correct, erroneous steps, and inherited errors, and predicts the source of each inherited error. By tracking these dependencies, the PRM can use later steps to locate earlier errors that were initially undetected and guide revision from their source. We show that revising from predicted error sources improves answer performance over strictly restarting from the first detected error. Our approach improves answer accuracy over binary PRM and naive pessimistic PRM by mimicking a smarter process supervision.


\end{abstract}

\section{Introduction}
In many medical applications, the reasoning behind the final answer is as important as the answer itself. Early errors can propagate to later reasoning steps, and a correct final answer does not necessarily imply correct intermediate reasoning \citep{uesato2022process}. Learned verifiers score the complete solutions \citep{cobbe2021verifiers}, while process reward models (PRMs) evaluate intermediate steps \citep{lightman2024lets}. 
\begin{figure}[t]
\centering
\includegraphics[width=\columnwidth]{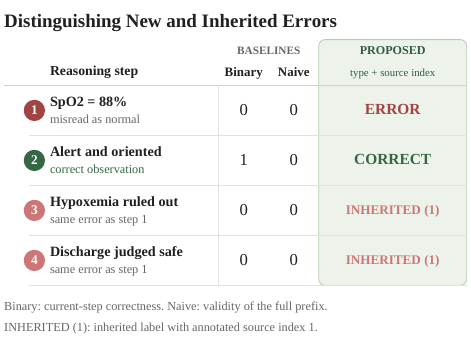}
\caption{Step labels and error sources. Steps 3 and 4 inherit the error at step 1, while step 2 remains \correct.}
\label{fig:method}
\vspace{-3pt}
\end{figure}
%
In mathematical reasoning, process supervision can account for errors and subsequent self-correction, allowing correct steps after earlier mistakes \citep{yang-etal-2025-beyond-first}. Beyond mathematics, PRMs have also been studied across multiple domains and open-domain tasks \citep{zeng2025versaprm,zhang2025openprm,khalifa2026thinkprm}.
More specifically, in medical reasoning, Med-PRM verifies reasoning steps against retrieved medical knowledge \citep{yun-etal-2025-med}. Retrieved evidence guides search during generation by helping evaluate candidate reasoning steps \citep{sohn2026pra}. Search also supports learning by producing reasoning paths for training, as illustrated in MedS$^3$, which combines these paths with process rewards to train medical reasoners \citep{jiang2026meds3}. Similarly, Med-REFL uses explored reasoning paths to learn corrective actions from preferences \citep{yang2025medrefl}. Alongside these approaches, annotated benchmarks support evaluation of step-level error detection \citep{zheng2025processbench,song2025prmbench}, including fine-grained evaluation in medical reasoning \citep{wu2026medprmbench}.

We introduce a different view by proposing the first pessimistic PRM while testing it for medical reasoning. This Pessimistic PRM aims to detect errors early and identify where revision should begin. Later reasoning can lead the model to revisit an earlier step, even if it initially judged that step correct.
Conversely to most previously proposed PRMs that only discriminate correct from erroneous steps, our PRM predicts three labels: \correct\ for a correct step, \errlabel\ for a step that introduces a new error, and \inherited\ for a step that continues an earlier error.
For inherited steps, it further predicts the \textit{source index} identifying the earlier step where the error was introduced (Figure~\ref{fig:method}). 
We apply pessimism selectively: steps that build on an earlier error remain incorrect, while correct steps can still receive \correct\ after an error. Thus, mimicking a cautious verification process. We compare our model with a binary PRM and a naive pessimistic PRM that labels every step from the first error onward as incorrect.
Our model yields the best scores on MedQA~\citep{jin2021medqa} for error detection and answer accuracy, and on MedXpertQA-Text~\citep{zuo2025medxpertqa} for out-of-domain evaluation. On MedQA, we also test whether revising from the predicted source improves answer accuracy over restarting at the first detected error. 
The improved performance shows that our novel pessimistic PRM is suited to a high-stakes reasoning task such as medical reasoning and can support cautious evaluation.
We will release our code, the trained PRM (Apache 2.0) and the annotated traces (CC BY 4.0).
\section{Pessimistic Process Reward Model}
\label{sec:method}
Our pessimistic PRM is trained on automatically labeled reasoning steps. At inference time, it determines whether revision is needed and where revision should begin.
\paragraph{Step labels.}
For a reasoning trace $s_{1:T}$ with $T$ steps, a judge model assigns each step a label $c_t\in\{\correct,\errlabel,\inherited\}$: \correct\ for a medically and logically correct step; \errlabel\ for a step that introduces a new error; and \inherited\ for a step that continues an earlier error without introducing a separate one, even if the continuation is logically correct. If a step both continues an earlier error and introduces a new one, the judge assigns \errlabel. A later step can still receive \correct\ if it does not continue an earlier error and is medically and logically correct.
For an \inherited\ step, the judge records a source index $k_t<t$ pointing to the earlier step where the error was introduced. If several source indices are annotated, we use the smallest as the target. Correct steps can follow an error, but a correct conclusion alone is insufficient for a \correct\ label. Appendix~\ref{app:annotation} shows full annotation rules, including corrections and uncertainty.

\paragraph{PRM training.}
\label{sec:training}
At step $t$, the PRM receives the question, the retrieved medical evidence (documents from medical reference corpora, following Med-PRM \citep{yun-etal-2025-med}), and the reasoning prefix $s_{1:t}$. Let $h_t$ be the hidden state at the end of that step. A single linear projection, $[u_t;v_t]=Wh_t+b$, produces logits $u_t\in\mathbb{R}^{3}$ for the three labels and $v_t\in\mathbb{R}^{M}$ for source indices, where $M$ is the maximum number of steps. Separate softmax functions give label probabilities $p_t$ and source probabilities $q_t$. We mask source indices $k\geq t$ and the \inherited\ label at step 1. At inference, source indices are not restricted by earlier predicted labels: a later \inherited\ prediction can point to a step previously judged \correct. This allows the PRM to use the longer reasoning prefix to locate earlier errors that were initially undetected when less context was available.

We train the PRM with cross-entropy to predict step labels. For steps annotated \inherited, we add a cross-entropy loss for the source index. For a trace with $T$ steps, we define the loss as follows:
\begin{equation}
\mathcal{L}=-\frac{\sum_{t=1}^{T}\log p_t(c_t)}{T}
-\frac{\lambda\sum_{t\in I}\log q_t(k_t)}{\max(1,|I|)},
\label{eq:loss}
\end{equation}
where $I=\{t:c_t=\inherited\}$ and $\lambda$ weights the source loss. The second term is zero when $I$ is empty. In each batch, we average the label loss over all valid steps and the source loss over annotated \inherited\ steps. 

\paragraph{Generation and revision.}
\label{sec:revision}
The generator samples $N$ complete reasoning traces independently per question. The PRM then evaluates each prefix and assigns the current step the score $r_t=p_t(\correct)$. A step is flagged when $r_t<\tau$ (with the threshold $\tau$ selected on development data).
For a trace with flagged steps, we inspect the last flagged step $t$ and select the more likely of \errlabel\ and \inherited. For \errlabel, revision starts at $t$; for \inherited, it starts at the most likely source index, $\hat k_t=\arg\max_{k<t}q_t(k)$. The generator receives the unchanged prefix before this point and an instruction to write a corrected continuation. It regenerates the chosen step and the full suffix, including the final answer. We recompute all step scores and source predictions for the revised trace before any further revision. Appendix~\ref{app:revision} gives the scheduling and stopping rules.
We score each complete original or revised trace by its minimum step score, $\min_{1\leq t\leq T}r_t$. \textbf{SC+RM} (Self-Consistency + Reward Model) sums these scores by final answer and selects the answer with the highest total; \textbf{Revision} returns the answer from the highest-scoring trace. We also run our PRM with a first-error rule that restarts at the earliest flagged step, keeping all other settings fixed.

\section{Experimental Setup}
\paragraph{Data and models.}
We use MedQA \citep{jin2021medqa} with five answer options for training and evaluation, and MedXpertQA-Text \citep{zuo2025medxpertqa} for out-of-domain evaluation, reporting Understanding and Reasoning separately. We initialize all our PRMs from Qwen3-8B \citep{qwen3technicalreport} and use the same training traces, retrieved documents, step boundaries, and optimization settings. We also use Qwen3-8B as a frozen generator for initial traces and revised continuations. To annotate step labels and source indices for PRM training, we provide DeepSeek-V4-Flash \citep{deepseekai2026deepseekv4} with retrieved medical documents (Appendix~\ref{app:annotation}). Agreement with independent human annotations is reported in Table~\ref{tab:human-review-results}. See training settings in Appendix~\ref{app:config}.  

\paragraph{Baselines.}
We compare our model with binary and naive pessimistic PRMs trained on targets derived from the same annotations. The binary target is $\ell_t=\mathbf{1}[c_t=\correct]$; the naive target is $y_t=\prod_{j\leq t}\ell_j$ and remains zero from the first error onward. All three PRMs use the minimum step score as the trace score, keeping scoring and answer selection fixed across supervision methods. Table~\ref{tab:qa} also presents the performance of related approaches, including Med-PRM \citep{yun-etal-2025-med}, Med-REFL \citep{yang2025medrefl}, and MedS$^3$ \citep{jiang2026meds3}. Configuration details in Appendix~\ref{app:config}.

\paragraph{Revision strategy.}
Table~\ref{tab:qa} groups our experiments into \textbf{SC+RM} and \textbf{Revision}. \textbf{SC+RM} combines Self-Consistency \citep{wang2023selfconsistency} with PRM scoring, following Med-PRM \citep{yun-etal-2025-med}. It starts from the same $N = 32$ independently generated traces per question and allows one revision attempt per flagged candidate. Complete original and revised traces are grouped by final answer; the answer with the highest sum of trace scores is selected (Section~\ref{sec:revision}). Binary and naive PRMs restart at the first flagged step; our PRM chooses the restart point from the last flagged step. \textbf{Revision} starts from one shared trace per question and repeats this process. On 1,273 MedQA test questions, each PRM condition has a budget of 128 generated steps, including the initial trace and failed attempts, with at most 256 tokens per step. We also compare both restart rules with our PRM and threshold fixed. Thresholds and token limits are selected on development data. Appendix~\ref{app:revision} gives the scheduling and stopping rules.

\paragraph{Metrics and cost.}
Step-level error detection complements answer-level selection when evaluating PRMs \citep{zhang-etal-2025-lessons}. ProcessBench tests first-error identification in mathematical reasoning \citep{zheng2025processbench}, while PRMBench assesses fine-grained process errors \citep{song2025prmbench}. On annotated MedQA traces, we evaluate step predictions using the F1 score for error detection, macro-F1 over the three labels, and inherited accuracy (Table~\ref{tab:steps}). Inherited accuracy requires predicting both the \inherited\ label and the annotated source index on reference inherited steps. We also report final answer accuracy (Table~\ref{tab:qa}) and measure generation cost using generated tokens and total GPU time for generation and PRM scoring. 

\section{Results and Analysis}
    
\begin{figure}[t]
\centering
\includegraphics[width=\columnwidth]{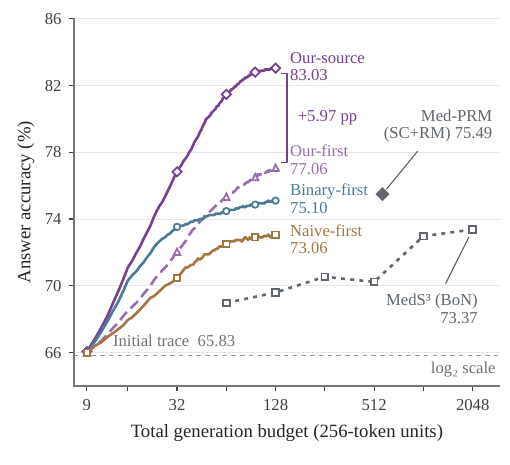}
\caption{MedQA answer accuracy versus total budget (initial generation + revision). ``Source'' and ``first'' denote predicted-source and first-error revision.}
\label{fig:efficiency}
\vspace{-3pt}
\end{figure}

\subsection{Step Evaluation}
Table~\ref{tab:steps} reports error detection, step classification, and inherited accuracy on MedQA.
Our PRM achieves a higher error-detection F1 score (0.852) than both the binary and naive PRMs. This gain may stem from learning to distinguish new errors from inherited errors while treating both as erroneous steps. It also achieves a macro-F1 score of 0.812 and correctly predicts both the \inherited\ label and the annotated source index on 79.8\% of reference inherited steps. Further details on the evaluation metrics are provided in Appendix~\ref{app:metrics}. Higher step-level F1 does not always coincide with higher answer accuracy. The naive PRM achieves higher error-detection F1 than the binary PRM but lower MedQA answer accuracy under both SC+RM and Revision settings (Table~\ref{tab:qa}).

\begin{table}[t]
\centering\small
\setlength{\tabcolsep}{3pt}
\begin{tabularx}{\columnwidth}{@{}Yccc@{}}
\toprule
Model & Error F1 $\uparrow$ & Macro-F1 $\uparrow$ & Inherited acc. $\uparrow$ \\
\midrule
Binary & 0.688 & n/a & n/a \\
Naive & 0.754 & n/a & n/a \\
Pessimistic - Ours & \textbf{0.852} & 0.812 & 0.798 \\
\bottomrule
\end{tabularx}
\caption{Step evaluation on MedQA. Inherited accuracy measures whether both the \inherited\ label and the source index are correctly predicted. n/a: not applicable.}
\label{tab:steps}
\vspace{-3pt}
\end{table}

\begin{table}[t]
\centering\small
\setlength{\tabcolsep}{3pt}
\begin{tabularx}{\columnwidth}{@{}Yrrr@{}}
\toprule
& MedQA & \multicolumn{2}{c}{MedXpertQA-Text} \\
\cmidrule(lr){3-4}
Method / restart rule & (5 options) & U. & R. \\
\midrule
\multicolumn{4}{@{}l@{}}{\textit{Prior work}} \\
Med-PRM & \textbf{75.49} & n/r & n/r \\
Med-REFL & \underline{73.74} & 20.09 & 18.06 \\
MedS$^3$ & 72.97 & n/r & n/r \\
\midrule
\multicolumn{4}{@{}l@{}}{\textit{SC+RM}} \\
Binary / first error & \underline{73.76} & 19.69 & 18.32 \\
Naive / first error & 71.01 & \underline{20.54} & \underline{19.51} \\
Ours / predicted source & \textbf{77.85} & \textbf{22.07} & \textbf{21.66} \\
\midrule
\multicolumn{4}{@{}l@{}}{\textit{Revision}} \\
Initial trace (no PRM) & 65.83 & 19.86 & 16.71 \\
Binary / first error & 75.10 & 20.31 & \underline{18.39} \\
Naive / first error & 73.06 & \textbf{21.78} & 18.35 \\
Ours / first error & \underline{77.06} & 20.21 & 17.97 \\
Ours / predicted source & \textbf{83.03} & \underline{21.12} & \textbf{20.58} \\
\bottomrule
\end{tabularx}
\caption{Answer accuracy on medical QA benchmarks (\%). SC+RM uses 32 initial traces and one revision round; Revision starts from one shared trace. U./R.: Understanding/Reasoning; n/r: not reported. Bold and underline mark the best and second-best score per block.}
\label{tab:qa}
\vspace{-3pt}
\end{table}


\subsection{Medical QA and Revision}
\paragraph{SC+RM.}
Our PRM achieves 77.85\% on MedQA and 22.07\% and 21.66\% on MedXpertQA-Text Understanding and Reasoning (Table~\ref{tab:qa}), outperforming binary and naive PRMs on all three evaluations. It also exceeds Med-PRM on MedQA, using the same SC+RM aggregation rule and an 8B generator. Naive supervision trails binary supervision on MedQA but leads on both MedXpertQA question types. Appendix~\ref{app:config} details the model and inference settings.

\paragraph{Revision.}
Predicted-source revision improves MedQA answer accuracy from 77.06\% to 83.03\%, a gain of 5.97\% over first-error revision (95\% paired CI: [3.8, 7.8] points). Compared with the initial trace without revision (65.83\%), this represents  a relative improvement of 26.13\%.
The comparison between restart rules also supports using source predictions to choose where revision begins. A later \inherited\ prediction can redirect revision to an earlier source that was not initially flagged, whereas first-error revision could preserve a prefix contaminated by an earlier undetected error.
On MedXpertQA-Text, predicted-source revision achieves 21.12\% on Understanding and 20.58\% on Reasoning, improving over first-error revision with the same PRM by 0.91 and 2.61 percentage points, respectively.
Figure~\ref{fig:efficiency} compares MedQA accuracy across generation budgets. Figure~\ref{fig:inference-time} (Appendix~\ref{app:revision}) reports accuracy versus total inference time per question, including generation and PRM scoring. Table~\ref{tab:qa-full} provides an extended comparison with larger and proprietary models.

\subsection{Error Source Prediction}
\label{sec:source-analysis}
Table~\ref{tab:sources} evaluates source accuracy on reference \inherited\ steps in MedQA, regardless of the predicted type. Our PRM achieves 84.1\%, compared with 54.6\% and 69.2\% for the first-error and nearest-error heuristics, respectively.
\begin{table}[t]
\centering\small
\setlength{\tabcolsep}{3pt}
\
\begin{tabularx}{\columnwidth}{@{}Ycc@{}}
\toprule
& \multicolumn{2}{c}{Source accuracy (\%)} \\
\cmidrule(lr){2-3}
Method & All & Initially undetected sources \\
\midrule
First predicted error & 54.6 & 0.0 \\
Nearest predicted error & 69.2 & 14.1 \\
Our PRM & \textbf{84.1} & \textbf{31.4} \\
\bottomrule
\end{tabularx}

\caption{Source accuracy on MedQA (\%). All: reference inherited steps. Initially undetected sources: reference inherited steps whose annotated source was not initially flagged ($r_{k_t}\geq\tau$).}
\label{tab:sources}
\vspace{-3pt}
\end{table}
For initially undetected sources, corresponding to earlier error steps missed during initial evaluation ($r_{k_t}\geq\tau$), our PRM achieves 31.4\%, compared with 0.0\% and 14.1\% for the first-error and nearest-error heuristics, respectively. These results support using later reasoning to locate earlier undetected errors. Appendix~\ref{app:metrics} defines both heuristics.

\section{Conclusion}
We propose a medical PRM that distinguishes new and inherited errors and predicts the source for inherited errors. 
By being pessimistic and not assuming a full reasoning as correct or false, it outperforms binary and naive PRMs on all three evaluations. Applied on open-weight models of the same range size, our pessimistic PRM outperforms all baselines and gives the best cost relative performance. More importantly, it yields higher accuracy than first-error revision on MedXpertQA-Text Understanding and Reasoning. We think this novel process supervision is suited for medical reasoning.

\section*{Limitations}
While our results are encouraging, our study has some limitations that motivate further investigation.
First, automated judgments may produce incorrect step labels or source indices, especially when medical evidence is incomplete or ambiguous. We provide the annotation judge with retrieved medical reference documents and use the same annotations for all controlled PRMs. We additionally review annotations using GPT-6 Luna and Gemini 3.8-Flash, complemented by checks by an author with medical knowledge and access to medical documentation (Appendix~\ref{app:annotation}). These checks aim to identify annotation errors while maintaining a common basis for the comparisons.
Second, we use Qwen3-8B as both the generator and the PRM backbone, so generalization to other model families and parameter sizes remains untested. This controlled setting supports comparisons of supervision and revision with a shared generator. We also evaluate out-of-domain performance on MedXpertQA-Text. The gains over binary and naive PRMs under SC+RM provide initial evidence of transfer beyond MedQA and motivate investigating whether similar accuracy gains can be achieved in other domains.

\section*{Acknowledgments}

The authors acknowledge the ANR (French National
Research Agency) for its financial support of the
LLM4ALL project (ANR-23-IAS1-0008).

This work was provided with AI computing and storage
resources by GENCI at IDRIS through grants
2026-AD011017683 and 2026-AD011011668R6
on the H100 partition of the Jean Zay supercomputer.







\section*{Ethical Considerations}
This study uses the publicly available MedQA and MedXpertQA-Text benchmarks and is intended for research on medical reasoning. Benchmark accuracy and PRM scores reflect performance on research tasks. Revised reasoning traces should be interpreted with appropriate caution, as errors or biases may remain. Clinical applications would require independent validation and oversight by qualified medical professionals.

\clearpage
\bibliography{custom}
\clearpage
\appendix

\section{Data and Model Configuration}
\label{app:config}

\paragraph{Data and traces.}
We use the English five-option version of MedQA \citep{jin2021medqa}, with the official splits of 10,178 training, 1,272 development, and 1,273 test questions. We generate 16 reasoning traces per training and development question, yielding 162,848 training traces and 20,352 development traces. We train the PRMs on traces from training questions and use traces from development questions for validation. DeepSeek-V4-Flash assigns step labels and source indices using the retrieved medical evidence (Appendix~\ref{app:annotation}). We evaluate out-of-domain performance on MedXpertQA-Text and report results separately for Understanding and Reasoning.

\paragraph{Retrieved evidence.}
We use the MedCPT bi-encoder and cross-encoder to retrieve and rerank passages from Clinical Guidelines, StatPearls, and Medical Textbooks \citep{yun-etal-2025-med,xiong2024medrag}. Following Med-PRM, training queries combine the question with a reasoning trace that leads to the correct answer. At inference, we use the question and answer options. We retrieve 64 passages per corpus and retain the top 16 after deduplication and reranking. The three PRMs use the same retrieved passages. Corpus versions are fixed before trace generation and recorded in the experiment manifest.

\paragraph{PRM training.}
All three controlled PRMs use the \texttt{Qwen/Qwen3-8B} checkpoint \citep{qwen3technicalreport}. We train LoRA adapters \citep{hu2022lora} on the attention and feed-forward projections with rank 32, $\alpha=64$, and dropout 0.05. The PRM output projection is trained in full. We use AdamW, excluding biases and normalization parameters from weight decay. Table~\ref{tab:config} summarizes the remaining settings. Training uses BF16 on four NVIDIA H100 80~GB GPUs, with two traces per GPU and eight gradient accumulation steps, giving an effective batch of 64 traces. We use gradient checkpointing and optimized attention. The three PRMs share training traces, retrieved evidence, data order, optimization settings, and seeds, but differ in their supervision targets and output layers. Our PRM combines the normalized label and source losses with equal weight ($\lambda=1.0$ in Equation~\ref{eq:loss}).

\begin{table}[t]
\centering\small
\begin{tabularx}{\columnwidth}{@{}Yl@{}}
\toprule
Setting & Value \\
\midrule
LoRA learning rate & $2\times10^{-5}$ \\
Output projection learning rate & $1\times10^{-4}$ \\
Effective batch size & 64 traces \\
Training epochs & 3 \\
Weight decay & 0.01 \\
Learning rate schedule & Cosine, 5\% warmup \\
Gradient clipping norm & 1.0 \\
Maximum input length & 4,096 tokens \\
Training seeds & 42, 43, 44 \\
\bottomrule
\end{tabularx}
\caption{Training settings shared by the three controlled PRMs. Input length includes retrieved evidence and the reasoning prefix.}
\label{tab:config}
\end{table}

\paragraph{Model selection and inference.}
For each PRM, we select the checkpoint with the highest error-detection F1 score on MedQA development traces. We choose its threshold $\tau$ by final answer accuracy on development questions under the same generation budget. The checkpoint and threshold remain fixed when comparing the two restart rules with our PRM. Each trace contains 3--9 steps ($M=9$), including the final answer, with at most 256 tokens per step. This limit is distinct from the cumulative budget of 128 generated steps per question (including initial generation and all revision attempts) used in Figure~\ref{fig:efficiency}. Appendix~\ref{app:revision} describes the generation and stopping rules.

\paragraph{Related methods.}
Med-PRM \citep{yun-etal-2025-med} trains a PRM to judge each reasoning step against retrieved medical evidence. Its fine-tuned Llama3.1-8B generator produces 64 candidate traces, which are scored by the PRM. SC+RM selects the answer with the highest sum of trace scores.
Med-REFL \citep{yang2025medrefl} explores reasoning and reflection paths with Tree of Thoughts and evaluates the resulting steps to construct preference pairs. It fine-tunes HuatuoGPT-o1-8B with direct preference optimization to favor effective reasoning and self-correction.
MedS$^3$ \citep{jiang2026meds3} uses Monte Carlo Tree Search to generate reasoning traces and train both a generator and a PRM. At inference, the PRM scores 32 candidate traces by their lowest step score, and the highest-scoring trace is selected.

\section{Annotation and Review}
\label{app:annotation}

\paragraph{Automatic annotation.}
We use DeepSeek-V4-Flash to annotate reasoning traces with retrieved medical evidence, following Med-PRM \citep{yun-etal-2025-med}. The judge receives the question, answer options, reference answer, medical documents, and complete trace with numbered steps. It returns one JSON entry per step containing the label, source index, supporting document IDs, and a brief justification. The PRM receives only the question, retrieved documents, and reasoning prefix ending at the evaluated step, without the reference answer or later steps.

\paragraph{Step labels and sources.}
We apply the three labels defined in Section~\ref{sec:method}. For \inherited, the judge follows dependencies back to the \errlabel\ step that introduced the error, rather than returning an intermediate \inherited\ step. If several originating errors contribute, it returns the smallest source index. Indices are one-based and must point to an earlier step; the first step cannot be \inherited.

A correct final answer does not validate earlier reasoning, and a wrong answer does not invalidate every preceding step. A hypothesis is not an error simply because it is later rejected, and missing information is not an observed negative finding. Missing support in the retrieved documents alone is insufficient to establish an error. A valid correction must repair the earlier error; merely announcing reconsideration is insufficient. Earlier errors keep their labels after a correction, while subsequent steps can receive \correct\ if they no longer continue the error.

\paragraph{Independent review.}
GPT-6 Luna and Gemini 3.8-Flash independently reannotated the same 700 MedQA traces: 200 random traces per split and 50 difficult traces each from training and development. They did not see other judges' annotations or PRM predictions.

An author with medical knowledge independently annotated 200 traces from distinct questions: 25 random traces each from training and development, 100 random test traces, and 50 difficult test traces. Difficult cases covered source ambiguity, inheritance chains, explicit corrections, or label disagreements and were selected without using PRM performance. The author then resolved disagreements using medical documents and recorded the corrections.

\paragraph{Human review results.}
Table~\ref{tab:human-review-results} compares the three judges with the initial human annotation on MedQA test traces, before adjudication. We report exact label agreement and Cohen's $\kappa$. Sources are compared only when both annotators assign \inherited\ with a source index. All three judges show lower agreement on difficult traces.

\begin{table}[!htbp]
\centering\small
\setlength{\tabcolsep}{3pt}
\begin{tabularx}{\columnwidth}{@{}Yccc@{}}
\toprule
Judge & Labels (\%) & $\kappa$ & Sources ($n/N$) \\
\midrule
\multicolumn{4}{@{}l}{\textit{Random test traces (100)}} \\
DeepSeek-V4-Flash & 76.2 & 0.61 & $29/41$ \\
GPT-6 Luna & 78.4 & 0.66 & $33/43$ \\
Gemini 3.8-Flash & 77.1 & 0.63 & $31/42$ \\
\midrule
\multicolumn{4}{@{}l}{\textit{Difficult test traces (50)}} \\
DeepSeek-V4-Flash & 59.8 & 0.39 & $17/42$ \\
GPT-6 Luna & 64.1 & 0.46 & $22/44$ \\
Gemini 3.8-Flash & 61.5 & 0.42 & $19/43$ \\
\bottomrule
\end{tabularx}
\caption{Agreement of each automated judge with the initial human annotation on MedQA test traces. Sample sizes count traces from distinct questions; $n/N$ gives matching source indices over comparable indices.}
\label{tab:human-review-results}
\end{table}

\paragraph{Evaluation references.}
DeepSeek provides the automatic reference annotations for the primary step evaluation: four initial traces for each of the 1,273 MedQA test questions, giving 5,092 traces shared by the three PRMs. References were fixed before scoring. Human test annotations were not used to tune the PRMs. Appendix~\ref{app:metrics} defines the evaluation metrics.

\FloatBarrier

\section{Generation and Revision Details}
\label{app:revision}

\suppressfloats[t]
\begin{figure}[t]
\centering
\includegraphics[width=\columnwidth]{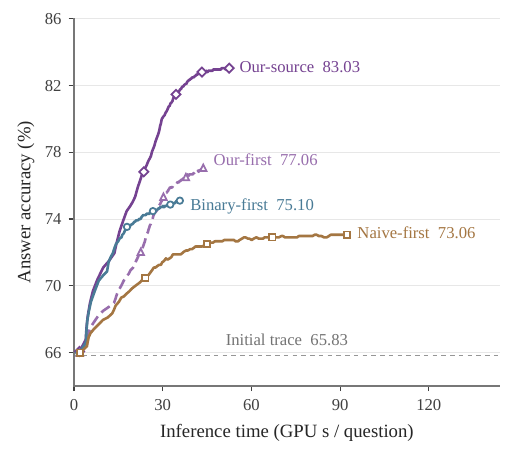}
\caption{Answer accuracy versus inference time on MedQA. ``Source'' and ``first'' denote predicted-source and first-error revision, respectively.}
\label{fig:inference-time}
\end{figure}

\paragraph{Generation settings.}
The frozen Qwen3-8B generator uses \texttt{temperature=0.7}, \texttt{top\_p=0.8}, \texttt{top\_k=20}, and \texttt{enable\_thinking=False}. These settings are identical for training traces, initial generation, and revisions. Each trace contains 3--9 numbered reasoning steps ($M=9$), with the final answer in the last step. Each call generates one step with \texttt{max\_new\_tokens=256} and \texttt{<END\_STEP>} as the stop string. A final step contains the selected option in \texttt{<FINAL>...</FINAL>}. Appendix~\ref{app:prompts} provides the prompts.

\paragraph{Restart rules.}
We select the restart point as described in Section~\ref{sec:revision}. The generator receives the question, retrieved evidence, preserved prefix, and the same revision instruction across methods. We retain only the prefix before the restart point and regenerate the entire suffix, including the final answer. The two restart rules using our PRM share its checkpoint, threshold, and initial traces. Additional controls use the nearest earlier predicted \errlabel\ step, falling back to the inspected step if none exists, or the reference source index (oracle). Reference indices are used only in the oracle control.

\paragraph{SC+RM.}
SC+RM starts from the same 32 initial traces per question and processes them in generation order, allowing at most one revision per flagged trace. Complete original and revised traces enter the same pool. We sum their minimum step scores by final answer and select the answer with the highest total. Ties are broken by the highest individual trace score, then by a uniform draw seeded from the experimental seed and question identifier. All three PRMs use this rule. The per-question ceilings are 64 complete candidates, 576 newly generated steps, and 147,456 newly generated tokens; actual consumption depends on the flagged traces and suffix lengths.

\paragraph{Iterative revision.}
Revision starts from one shared initial trace per question. Each PRM condition has a cumulative budget of 128 generated steps, including initial generation and failed or truncated attempts (Figure~\ref{fig:efficiency}). Preserved prefixes are not counted again. Each complete revision is renumbered and rescored; failed attempts leave the previous complete trace active. Revision stops when no steps are flagged or the budget is exhausted. We select the complete candidate with the highest minimum step score, breaking ties by generation order. Incomplete traces, including those reaching nine steps without a final answer, consume budget but cannot be selected. A question with no complete candidate counts as a failure.

\paragraph{Cost measurement.}
Cost totals include retrieval, generation, and PRM scoring for all attempts. Figures~\ref{fig:efficiency} and~\ref{fig:inference-time} report MedQA accuracy against the cumulative generation budget and total GPU time per question, respectively. The 128-step budget applies to Revision; SC+RM follows the candidate limits above.

\section{Evaluation Details}
\label{app:metrics}

\paragraph{Step metrics.}
We compute error-detection F1 over all evaluated steps, treating \errlabel\ and \inherited\ as the positive class and flagging predictions with $r_t<\tau$. All three PRMs use the same reference labels; rejecting a correct step after an earlier error therefore counts as a false positive. Macro-F1 averages the F1 scores of the three labels, predicted by $\arg\max_c p_t(c)$.

\paragraph{Source metrics.}
Source accuracy measures the fraction of reference \inherited\ steps with the correct source index, regardless of the predicted label. Inherited accuracy additionally requires the predicted label to be \inherited. Both use all reference \inherited\ steps with a source index as the denominator. Each step counts separately, even when several steps share a source. We use the earliest annotated source when several errors contribute, following Appendix~\ref{app:annotation}.

\paragraph{Source prediction comparison.}
Table~\ref{tab:sources} evaluates initial traces before revision, using the same PRM checkpoint for all three methods. The first-error and nearest-error heuristics select the earliest and latest preceding step predicted as \errlabel, respectively; absence of such a step counts as incorrect. Our PRM selects $\arg\max_{k<t}q_t(k)$ without restricting earlier predicted labels. All methods are evaluated on the same reference inherited steps. The initially undetected subset contains steps whose annotated source was not flagged when first evaluated ($r_{k_t}\geq\tau$).

\paragraph{Answer accuracy.}
Answer accuracy is the fraction of questions with a correct selected answer, regardless of errors in the accompanying reasoning.

\paragraph{Seeds and confidence intervals.}
Our results in Tables~\ref{tab:steps}--\ref{tab:sources} are means over seeds 42, 43, and 44. We estimate the 95\% confidence interval for the MedQA accuracy difference between the two restart rules using 10,000 paired bootstrap samples of test questions. Both methods use the same sampled questions in each replicate; the bounds are the 2.5th and 97.5th percentiles.

\clearpage


\section{Prompts}
\label{app:prompts}
We use the following prompts to generate reasoning steps, revise traces, and annotate step labels and error sources.

\paragraph{Generation prompt.}
\begin{Verbatim}[fontsize=\footnotesize,breaklines=true,breakindent=0pt,breaksymbolleft={}]
Solve the medical multiple-choice question using the supplied evidence.
Write one concise reasoning step per response. Do not invent observed findings.
Discuss hypotheses as hypotheses. Each step must fit within the token limit.
Do not include private thinking tags, JSON, or more than one step.
End a reasoning step with <END_STEP>.
When ready to answer, write a final step containing your justification and exactly
one answer marker: <FINAL>A</FINAL> (replace A by the chosen option letter).
The final answer is itself a step. Finish within the stated total step limit.
\end{Verbatim}

\paragraph{Revision instruction.}
\begin{Verbatim}[fontsize=\footnotesize,breaklines=true,breakindent=0pt,breaksymbolleft={}]
The process verifier requested revision from step {restart}.
Preserve the supplied prefix exactly. Replace step {restart} and the entire suffix
with a corrected continuation. Reassess medical and logical claims; the restart
index does not tell you what the correct answer is. Write only the next step now.
The corrected suffix must end with a final answer within the remaining steps.
\end{Verbatim}

\newpage
\paragraph{Annotation prompt.}
\begin{Verbatim}[fontsize=\footnotesize,breaklines=true,breakindent=0pt,breaksymbolleft={}]
You annotate a complete medical reasoning trace. Use the question,
options, reference answer, and retrieved documents. Return JSON only.
Assign one label per step:
- CORRECT: medically and logically correct, without continuing an earlier error.
- ERROR: introduces a new error. If a step both inherits an error and introduces
  a separate new error, ERROR takes precedence; set mixed_error=true.
- INHERITED: continues an earlier error without introducing a separate new one,
  even if the continuation is logically consistent with the incorrect premise.
For INHERITED, follow dependencies back to the ERROR step where the error began,
not an intermediate INHERITED step. Use one-based indices strictly earlier than
the current step. If several originating errors contribute, return their smallest
index as source, and list all originating indices in contributing_sources.
The first step cannot be INHERITED. CORRECT and ERROR have source=null.
A later independent correct step can be CORRECT after an error. A correct final
answer does not validate earlier reasoning; a wrong answer does not invalidate
all preceding steps. A hypothesis is not erroneous simply because later rejected.
Missing information is not an observed negative finding. Lack of support in the
retrieved documents alone does not establish an error. An explicit correction is
valid only if it actually repairs the earlier mistake; merely announcing a
reconsideration is insufficient. Earlier labels stay unchanged after a correction.
Include supporting document IDs only from the supplied evidence (or []), a brief
justification, an uncertainty flag, and a valid_correction flag.
Output schema:
{"steps": [{"index": 1, "label": "ERROR", "source": null,
"contributing_sources": [], "document_ids": [], "justification": "brief reason",
"uncertain": false, "mixed_error": false, "valid_correction": false}]}
\end{Verbatim}

\section{Extended Benchmark Comparison}
\label{app:extended-qa}
Table~\ref{tab:qa-full} extends Table~\ref{tab:qa} with larger open-weight models and proprietary models. Related works follow the evaluation settings of their respective studies, so generation budgets differ.

\begin{table*}[p]
\centering\small
\setlength{\tabcolsep}{6pt}
\begin{tabularx}{\textwidth}{@{}Ycrrr@{}}
\toprule
& & & \multicolumn{2}{c}{MedXpertQA-Text} \\
\cmidrule(lr){4-5}
Model / method & Generator size & MedQA (5 options) & Understanding & Reasoning \\
\midrule
\multicolumn{5}{@{}l@{}}{\textit{Proprietary models}} \\
Gemini 2.0 Flash$^{a}$ & -- & 85.23 & n/r & n/r \\
GPT-4o-mini$^{a}$ & -- & 74.31 & n/r & n/r \\
GPT-3.5-turbo$^{a}$ & -- & 65.44 & n/r & n/r \\
o4-mini$^{a}$ & -- & 91.12 & n/r & n/r \\
o3-mini$^{a}$ & -- & 90.97 & n/r & n/r \\
\midrule
\multicolumn{5}{@{}l@{}}{\textit{Larger open-weight models}} \\
DeepSeek-R1$^{a}$ & 671B & 89.87 & n/r & n/r \\
QwQ$^{a}$ & 32B & 81.62 & n/r & n/r \\
Sky-T1-Preview$^{a}$ & 32B & 73.53 & n/r & n/r \\
Qwen3-30B-A3B$^{b}$ & 30B & 81.74 & 21.73 & 19.88 \\
Qwen3-14B$^{b}$ & 14B & 79.03 & 19.86 & 20.20 \\
Phi-3-14B$^{b}$ & 14B & 69.60 & 17.66 & 14.08 \\
Gemma-3-12B$^{b}$ & 12B & 65.67 & 16.81 & 14.24 \\
Qwen2.5-14B$^{b}$ & 14B & 65.12 & 13.92 & 12.95 \\
\midrule
\multicolumn{5}{@{}l@{}}{\textit{General-purpose 8B models}} \\
Qwen3-8B$^{b}$ & 8B & 73.37 & 19.19 & 16.28 \\
Llama-3.1-8B$^{b}$ & 8B & 59.92 & 16.11 & 14.14 \\
\midrule
\multicolumn{5}{@{}l@{}}{\textit{Medical 8B models}} \\
Meerkat$^{a}$ & 8B & 69.13 & n/r & n/r \\
UltraMedical-3.1-8B$^{b}$ & 8B & 71.34 & 15.68 & 15.87 \\
HuatuoGPT-o1-8B$^{b}$ & 8B & 69.59 & 15.31 & 16.85 \\
AlphaMed-8B$^{b}$ & 8B & 67.79 & 20.24 & 21.91 \\
MedReason-8B$^{b}$ & 8B & 66.27 & 22.55 & 22.31 \\
\midrule
\multicolumn{5}{@{}l@{}}{\textit{Related medical methods}} \\
Med-PRM / SC+RM (64)$^{a}$ & 8B & 75.49 & n/r & n/r \\
Med-REFL / single trace$^{b}$ & 8B & 73.74 & 20.09 & 18.06 \\
MedS$^3$ / Best-of-32$^{c}$ & 8B & 72.97 & n/r & n/r \\
\midrule
\multicolumn{5}{@{}l@{}}{\textit{Our experiments: SC+RM}} \\
Binary / first error & 8B & \underline{73.76} & 19.69 & 18.32 \\
Naive / first error & 8B & 71.01 & \underline{20.54} & \underline{19.51} \\
Ours / predicted source & 8B & \textbf{77.85} & \textbf{22.07} & \textbf{21.66} \\
\midrule
\multicolumn{5}{@{}l@{}}{\textit{Our experiments: Revision}} \\
Initial trace (no PRM) & 8B & 65.83 & 19.86 & 16.71 \\
Binary / first error & 8B & 75.10 & 20.31 & \underline{18.39} \\
Naive / first error & 8B & 73.06 & \textbf{21.78} & 18.35 \\
Ours / first error & 8B & \underline{77.06} & 20.21 & 17.97 \\
Ours / predicted source & 8B & \textbf{83.03} & \underline{21.12} & \textbf{20.58} \\
\bottomrule
\end{tabularx}
\caption{Extended answer accuracy comparison (\%). Sources: $a$, \citet{yun-etal-2025-med}; $b$, \citet{yang2025medrefl}; $c$, \citet{jiang2026meds3}. Generator size gives nominal total parameters and excludes the PRM; -- denotes an undisclosed size. Qwen3-30B-A3B uses 3.3B active parameters \citep{qwen3technicalreport}. Our results are means over seeds 42, 43, and 44. Bold and underline mark the best and second-best scores within each of our inference blocks. n/r: not reported in the cited source.}
\label{tab:qa-full}
\end{table*}

\end{document}